\documentclass[11pt]{article}
\usepackage{acl}
\usepackage{lmodern}
\usepackage{times,latexsym}
\usepackage[T1]{fontenc}
\usepackage[utf8]{inputenc}
\usepackage{microtype}
\usepackage{algorithm}
\usepackage[noend]{algpseudocode}
\usepackage{amsmath,amssymb,booktabs,graphicx,xcolor}

\title{Imagine Before You Answer: Inference-Time Planning for Multi-Turn Dialogue}
\author{
    Fatemeh Fardno$^{1}$ \quad
    Vishesh Prasad$^{1}$ \quad
    Arindam Banerjee$^{2}$ \\
    $^{1}$Department of Electrical and Computer Engineering \\
    $^{2}$Siebel School of Computing and Data Science \\
    University of Illinois Urbana-Champaign \\
    \texttt{\{ffardno2,vprasad3,arindamb\}@illinois.edu}
}
\begin{document}
\maketitle
% TODO: distribution of rollouts and how it relates to the greedy, CMMMPI, create a commitee of judges and ranking based on majority of judges etc, curious about best-of-k
\begin{abstract}
RLHF-trained language models are typically optimized during
training for the quality of individual responses and deployed
with fixed parameters, without explicitly optimizing for how
each response shapes subsequent user behavior. Yet dialogue is inherently sequential: a response that appears preferable in isolation, such as a confident answer to an ambiguous request, may lead to a worse conversational outcome than a seemingly less helpful response, such as a clarifying question. We propose \textbf{imagined-conversation planning}, an inference-time method that couples a preference oracle, an LLM-based user simulator, and a conversation-level value function. For each candidate response, the model imagines how the
conversation would unfold over $H$ assistant--user exchanges,
evaluates the resulting trajectories using turn-level preference
rewards, a terminal conversation score, or their combination,
and selects the candidate with the highest estimated objective,
inspired by the principles of model predictive control
\cite{deb2026inference,bertsekas2022lessons}. We use a preference reward defined relative to a reference policy to avoid the degeneracy of comparing a policy against its own samples. We also discuss gradient-based local policy adaptation as an extension and examine the challenges of differentiating through discrete rollouts. We evaluate the resulting conversations on PRISM and ColBench, 
using multiple LLM-based evaluators to compare the three planning 
objectives against direct sampling and Best-of-$K$ selection.
Our preliminary results highlight the promise of turn-level planning on PRISM and of combined planning on ColBench. However, neither consistently outperforms best-of-$K$ selection, demonstrating the importance of objective design in inference-time dialogue planning.
% Our preliminary results highlight the promise of turn-level 
% planning, which achieves one of the two highest win rates in 
% four of the five evaluation settings, and demonstrate the 
% importance of objective design in inference-time dialogue 
% planning.

\end{abstract}

\section{Introduction}
Reinforcement learning from human feedback (RLHF) is the standard recipe for aligning large language models (LLMs) with human preferences: annotators or AI judges compare candidate responses, a preference model is fit to these comparisons, and the policy is optimized against it \cite{rafailov2023direct}. This paradigm is remarkably effective, but \emph{policy 
optimization typically occurs at training time rather than 
inference time}. After training, the policy is fixed, and inference is a single forward pass $a_t\sim\pi_\theta(\cdot\mid s_t)$ that neither adapts to the conversation at hand nor considers the long-term consequences of the response.

Conversations, however, are sequential decision problems. A response changes how the user reacts, which changes the rest of the interaction and ultimately whether it succeeds. While people anticipate this before speaking; deployed assistants typically do not. The gap is most visible for requests where the locally preferred response is not the globally best one: a fluent answer to an under-specified question can look better in a pairwise comparison than a clarifying question, yet lead to a worse conversation.

This paper addresses the following question:
\emph{Can an RLHF-trained model improve its responses at inference time by imagining future conversations?}

Our approach combines preference alignment with model-based planning \cite{deb2026inference,bertsekas2022lessons}, tailoring response selection to each conversation while keeping the underlying policy fixed. This motivation is related to reinforcement learning from human interaction (RLHI), which uses users' natural follow-up messages as feedback for learning \cite{jin2025era}. We instead use simulated interactions to guide response selection without retraining the model.

At each turn, our sampling-based planner proposes several responses, simulates subsequent user and assistant messages, and selects the candidate with the highest rollout score.\footnote{While GRPO also leverages sampled rollouts, 
it uses them to update policy parameters during training. 
In contrast, our approach uses rollouts to guide response 
selection at inference time, keeping the underlying policy 
parameters fixed.} Only the first response is executed. After observing the user's next message, the planner repeats this process from the updated history, allowing it to revise its decisions as the conversation unfolds.

The effectiveness of this planning procedure depends on how imagined conversations are scored. We compare three objectives: accumulated turn-level preferences, a terminal score of the conversation history, and their combination. Turn-level preferences provide local guidance, whereas terminal scoring directly assesses the resulting interaction. However, neither signal is guaranteed to predict what a real user will prefer. This motivates our investigation into how the choice of planning objective affects conversational outcomes. Our contributions are as follows:

% The central design question is how to score imagined conversations. We compare three objectives: accumulated turn-level preferences, a terminal score of the conversation history, and their combination. Turn-level preferences provide local guidance, whereas terminal scoring directly assesses the resulting interaction. However, neither signal is guaranteed to predict what a real user will prefer. Our contributions are as follows:
\begin{itemize}
\item \textbf{Inference-time dialogue planning.}
We formulate multi-turn response selection within a 
receding-horizon planning framework \cite{deb2026inference,mayne2000constrained,bertsekas2022lessons} comprising four components: 
a response policy, a user model, a preference oracle, and a 
conversation-level value function. We introduce a unified 
objective that incorporates two complementary aspects of 
dialogue quality: turn-level response preferences and 
overall conversational outcomes.

\item \textbf{Preference-based reward formulation.}
We formulate a Borda-style \cite{jamieson2015sparse} turn-level reward based on the 
expected preference of a response over responses sampled 
from a reference policy. We further consider a candidate-relative 
approximation that enables reward estimation through pairwise 
comparisons among sampled responses without explicitly 
training a reward model.

\item \textbf{Training-free planning algorithm.}
We develop a gradient-free, sampling-based planning algorithm 
that anticipates future user interactions while keeping 
the underlying language model fixed. The algorithm is 
compatible with black-box language models and requires 
neither additional model training nor access to model 
parameters or gradients. We also discuss potential extensions 
to gradient-based parameter adaptation and latent-space 
optimization.

\item \textbf{Empirical investigation of planning objectives.}
We evaluate turn-level, terminal-only, and combined planning 
on PRISM \cite{kirk2024prism} and ColBench \cite{zhou2025sweetrltrainingmultiturnllm}, comparing their performance against 
direct sampling and immediate preference-based selection. 
Our evaluation focuses on realized conversations rather than 
imagined trajectories and employs multiple LLM-based evaluators. 
The preliminary results highlight the promise of turn-level planning on PRISM and of combined planning on ColBench, and the importance of reward design in inference-time dialogue planning.
% The preliminary results highlight the promise of turn-level 
% planning and the importance of reward design in inference-time 
% dialogue planning.

% \textcolor{blue}{Vishesh: changed last sentence above}

\end{itemize}
\section{Related Work}
\label{sec:related}

\paragraph{Multi-turn preference optimization and reinforcement learning.}
Direct Preference Optimization (DPO) optimizes a language model directly 
from response preferences without explicitly training a reward model 
\citep{rafailov2023direct}. Extending preference optimization to multi-turn 
interactions requires accounting for the long-term consequences of 
individual responses. \citet{shani2024multi} formulate multi-turn alignment 
using preferences over complete conversations, while DMPO derives a 
multi-turn preference objective based on state-action occupancy measures 
and length-normalized trajectory comparisons \citep{shi2024direct}. 
REFUEL estimates differences in future rewards between candidate responses 
through self-generated conversations and optimizes the policy via 
relative-reward regression 
\citep{gao2025regressingrelativefutureefficient}.

Other approaches address multi-turn alignment through reinforcement 
learning. ArCHer employs hierarchical reinforcement learning to connect 
utterance-level value estimation with token-level policy optimization 
\citep{zhou2024archertraininglanguagemodel}, while Iterative PPO reduces 
multi-turn reinforcement learning to a sequence of single-turn RLHF 
problems using a Q-function estimated from logged conversations 
\citep{jiang2026iterativepolicyoptimizationbatchonline}.

Most closely related to our work are approaches that explicitly simulate 
future conversational turns. CollabLLM evaluates responses based on their 
long-term conversational outcomes estimated through simulated user 
interactions \citep{wu2025collabllmpassiverespondersactive}, while 
\citet{zhang2025modelingfutureconversationturns} construct preference 
labels for clarifying questions by simulating subsequent interactions. 
Unlike these approaches, which incorporate anticipated conversational 
outcomes into policy training, our framework incorporates them directly 
into inference-time decision-making. Specifically, we employ a receding-
horizon planning strategy that evaluates candidate responses through 
simulated future interactions and selects responses without updating 
the underlying language model.

\paragraph{Learning from interactive feedback.}
Human feedback during a conversation can also guide policy improvement. \citet{shah2016interactive} incorporate action-specific user feedback into dialogue policy learning. PLIAS extends interactive teaching to multi-action dialogue policies by asking human trainers to select among candidate outputs at each turn \citep{jhunjhunwala2020multi}. More recently, \citet{jin2025era} introduce reinforcement learning from human interaction (RLHI), which learns from natural user conversations through user-guided response rewrites and rewards conditioned on users' interaction histories. Our method shares the motivation of accounting for user reactions, but uses simulated replies for inference-time planning rather than observed feedback to update parameters.

\paragraph{Feedback granularity.}
Preference signals can assess different aspects and scales of an interaction. Fine-Grained RLHF provides rewards for segments within a response and separates feedback dimensions such as factuality, relevance, and completeness \citep{wu2023fine}. InterMT studies human preferences in multi-turn, interleaved image--text interactions, including both local and conversation-level feedback \citep{chen2026intermt}. These settings distinguish feedback within a response from feedback across dialogue turns. We study this distinction by comparing accumulated turn-level preferences, a terminal conversation score, and their combination as planning objectives.

% \paragraph{Inference-time alignment.}
% Inference-time alignment steers a frozen model without fine-tuning, most simply by selecting the best of $N$ samples under a reward model. Inference-time SPI goes further by emulating successive policy iteration: each iteration trains a value function on the guided policy's rollouts and uses it to direct chunk-level beam search \citep{zhang2025reinforcement}. Decisions are tokens within a single response, transitions are deterministic, and the reward and value models are trained on thousands of rollouts per iteration. Our decisions are whole responses, transitions depend on a simulated user's reply, and all scoring models are used without training.

\paragraph{Inference-time alignment.}
Inference-time alignment steers the behavior of a language model 
without updating its parameters. A simple approach is best-of-$N$ 
sampling, which selects the highest-scoring response among $N$ 
candidates using a reward model. More recently, inference-time 
Successive Policy Iteration (SPI) emulates iterative policy improvement 
by learning value functions from policy-generated rollouts and using 
them to guide search during response generation 
\citep{zhang2025reinforcement}. However, SPI operates within a 
single response, where actions correspond to tokens and state 
transitions are deterministic. In contrast, our framework operates 
at the conversational level, where actions correspond to complete 
responses and state transitions are stochastic, governed by user 
behavior. Moreover, our approach performs receding-horizon planning 
using off-the-shelf models, without requiring additional training 
of either the underlying policy or the scoring models.

% \paragraph{Inference-time dialogue planning.}
% Imagining future interactions has also been explored for dialogue planning. GDP-Zero uses a prompted LLM as a policy prior, user simulator, system model, and value function within open-loop Monte Carlo tree search, without additional model training \citep{yu2023gdpzero}. Our method uses sampled continuations with greedy response selection at imagined turns and replans after each observed user reply. Within this framework, we examine how turn-level preference rewards and terminal conversation scores affect response selection. SCOPE avoids the cost of LLM rollouts by modeling transitions and rewards in a learned semantic embedding space \citep{chen2025broadenscopeefficientmultiturn}, and CUP runs tree search against a deterministic surrogate user \citep{ling2026uncertaintyplanningsignalmultiturn}. Our method uses sampled continuations with greedy response selection at imagined turns and replans after each observed user reply. These works fix the planning objective, and to our knowledge, none compares turn-level and conversation-level scoring. Within this framework, we examine how turn-level preference rewards and terminal conversation scores affect response selection.

\paragraph{Inference-time dialogue planning.}
Imagining future interactions has also been explored for dialogue planning. GDP-Zero employs a prompted LLM as a policy prior, 
user simulator, system model, and value function within open-loop 
Monte Carlo tree search, without additional model training 
\citep{yu2023gdpzero}. SCOPE reduces the computational cost of LLM 
rollouts by modeling transitions and rewards in a learned semantic 
embedding space \citep{chen2025broadenscopeefficientmultiturn}, while 
CUP performs tree search using a deterministic surrogate user 
\citep{ling2026uncertaintyplanningsignalmultiturn}. In contrast, our 
framework adopts a receding-horizon planning strategy that evaluates 
candidate responses through sampled conversational continuations, 
uses greedy response selection along imagined trajectories, and 
replans after each observed user reply. Beyond the planning mechanism, 
our work investigates the role of the planning objective itself. 
While existing approaches typically adopt a fixed scoring objective, 
we systematically examine how turn-level preference rewards, terminal 
conversation scores, and their combination influence response 
selection and overall conversational quality.

% \paragraph{Evaluating dialogue quality.}
% PRISM connects human feedback to participants' preferences and backgrounds across diverse conversations \citep{kirk2024prism}. We use its opening prompts, but simulated follow-ups do not reproduce the original participants' preferences. ColBench complements these open-ended conversations with collaborative coding tasks in which a simulated user holds a hidden reference function that the assistant can recover only by asking; its authors use it to train a turn-level critic with privileged information \citep{zhou2025sweetrltrainingmultiturnllm}. LLM judges offer scalable evaluation while introducing position, verbosity, and self-preference biases \citep{zheng2023judging}. We therefore report evaluator-specific results and distinguish automated rankings from evidence of human benefit.
\paragraph{Evaluating dialogue quality.}
Evaluating multi-turn dialogue requires capturing both user 
preferences and task-specific outcomes. PRISM provides diverse 
human--LLM conversations that connect preference feedback to 
participants' backgrounds and individual preferences 
\citep{kirk2024prism}. We use its initial prompts to evaluate 
open-ended conversations, while recognizing that simulated user 
responses may not reflect the original participants' preferences. 
ColBench complements this setting with collaborative coding tasks 
in which the assistant must elicit information about a hidden 
reference function from the user. Originally introduced to train 
a turn-level critic with privileged information, it provides a 
structured setting for evaluating goal-oriented interactions 
\citep{zhou2025sweetrltrainingmultiturnllm}. Although LLM-based 
judges enable scalable evaluation, they are susceptible to 
position, verbosity, and self-preference biases 
\citep{zheng2023judging}. We therefore report results separately 
for each evaluator and interpret automated judgments as proxies 
for conversational quality rather than direct evidence of 
human preference or satisfaction.

\section{Problem Formulation}
\label{sec:ProblemSetup}

We model multi-turn dialogue as a finite-horizon Markov decision process, where the language model is the agent and the user is part of the environment. The state $s_t$ is the conversation history immediately before the assistant's response at time $t$. Given $s_t$, the assistant selects a response $a_t \sim \pi_\theta(\cdot \mid s_t)$, which serves as its action. The user then replies with $u_{t+1}$, and the state evolves as
\begin{equation}
s_{t+1} = s_t \mathbin{\oplus} (a_t, u_{t+1}),
\end{equation}
where $\oplus$ denotes concatenation. The user's reply is stochastic, inducing a transition distribution $P(s_{t+1}\mid s_t,a_t)$.

Each response receives a reward $r(s_t,a_t)$ that measures its desirability relative to alternative responses at the same state. Over a horizon of $T$ assistant responses, the agent seeks to maximize its expected discounted cumulative reward:
\begin{equation}
\max_{\pi}\;
\mathbb{E}_{\pi,P}\!\left[
\sum_{t=0}^{T-1}\gamma^t r(s_t,a_t)
\right],
\end{equation}
where $\gamma \in (0,1]$ is the discount factor.

Standard RLHF assumes a latent reward inducing preferences through the Bradley--Terry model, and a preference model $P_\psi(a_i\succ a_j\mid s)$; the policy is optimized offline and, at inference, sampled.  Our framework adds inference-time planning using four components:
\begin{enumerate}
\item \textbf{Policy} $\pi_\theta(a\mid s)$: the RLHF-trained language model that generates candidate responses.
\item \textbf{User model} $\widehat{P}_\phi(s'\mid s,a)$:
samples the user's reply, giving the next state. We use 
an LLM weaker than the base LLM as the user simulator 
to reduce computational costs and investigate whether 
inference-time planning can improve the base model's 
response selection without relying on a more capable 
language model.
\item \textbf{Preference oracle} $P_\psi(a_i\succ a_j\mid s)$: evaluates the relative quality of two responses at state $s$. We use a separate LLM judge, weaker than the base LLM, for these pairwise comparisons.
\item \textbf{Terminal value} $V_\omega(s)$: assesses the quality of the conversation history at the end of the planning horizon, complementing the turn-level preference scores.
\end{enumerate}
Next, we combine these components into an inference-time alignment procedure inspired by the model predictive control framework in \cite{deb2026inference}.

\section{Method}
\subsection{Preference Reward}
\label{sec:reward}

At state $s$, the policy samples $K \geq 2$ candidate responses $a^{(1)},\dots,a^{(K)} \sim \pi_\theta(\cdot\mid s)$. One way to score each candidate is its average preference probability against the others:
\begin{equation}
r^{\mathrm{Borda}}_\psi(s,a^{(i)})
=\frac{1}{K-1}\sum_{j\ne i}
P_\psi\big(a^{(i)}\succ a^{(j)}\mid s\big).
\end{equation}
This Borda score depends on the sampled comparison set. Consequently, the same response can receive different scores depending on its competitors, and changes to the policy also change the comparison distribution. 

To fix the comparison distribution, we instead evaluate each response against samples from a fixed reference policy $\pi_{\mathrm{ref}}$:
\begin{align}
    r_\psi(s,a)
    &= \mathbb{E}_{a'\sim\pi_{\mathrm{ref}}(\cdot\mid s)}
    \left[P_\psi(a\succ a'\mid s)\right] \notag \\
    &\approx \frac{1}{M}\sum_{m=1}^{M}
    P_\psi(a\succ a'_m\mid s),
    \label{eq:reward}
\end{align}
where $a'_1,\dots,a'_M \overset{\mathrm{i.i.d.}}{\sim}
\pi_{\mathrm{ref}}(\cdot\mid s)$. This reward is the probability, according to the preference oracle, that $a$ is preferred to a response drawn from the reference policy. The reference policy is assumed to be the frozen base model.
\subsection{Imagined Conversations}
For each candidate response $a_t^{(i)}$, the planner generates multiple possible continuations of the current conversation. Starting from $s_t$, it uses the user model to simulate a reply to $a_t^{(i)}$, producing the next imagined state. At this state, the policy samples $K$ responses and selects the one with the highest immediate preference reward defined in Eq.~\ref{eq:reward}. The user model then simulates another reply, and this process repeats for a total of $H$ assistant--user exchanges, including the initial response.

Repeating this procedure $N$ times for each candidate yields imagined conversations
\[
\tau^{(i,n)}
=\bigl(s_t,a_t^{(i)},s_{t+1}^{(i,n)},\ldots,s_{t+H}^{(i,n)}\bigr),
\quad n=1,\ldots,N.
\]
These conversations share the same initial response but may differ in subsequent user replies and assistant responses. Each conversation receives a discounted turn-level score
\begin{equation}
R_H(\tau^{(i,n)})
=\sum_{h=0}^{H-1}\gamma^h
r_\psi\bigl(s_{t+h}^{(i,n)},a_{t+h}^{(i,n)}\bigr),
\end{equation}
where $s_t^{(i,n)}=s_t$ and $a_t^{(i,n)}=a_t^{(i)}$. Averaging these scores estimates the candidate's expected performance across simulated continuations. Within each imagined conversation, future assistant responses are selected greedily by their immediate reward, without recursively invoking the full planner.

We can also augment the accumulated rewards with a value function that assesses the terminal state $s_{t+H}^{(i,n)}$. This provides a conversation-level assessment of the imagined outcome, as described next.

\subsection{Terminal Scoring and Planning Objectives}
Turn-level rewards evaluate individual responses, while a terminal score assesses the imagined conversation as a whole. We use an LLM judge to assign a score $V_\omega(s_{t+H})$ based on the complete history, considering progress toward the user's goal, correctness, helpfulness, and coherence. This score evaluates the outcome reached within the planning horizon, rather than estimating rewards beyond it.

We consider three planning objectives:
\begin{align}
J_{\mathrm{turn}}(\tau)
&= R_H(\tau),\\
J_{\mathrm{terminal}}(\tau)
&= V_\omega(s_{t+H}),\\
J_{\mathrm{combined}}(\tau)
&= R_H(\tau)
+\lambda\gamma^H V_\omega(s_{t+H}),
\end{align}
where $\lambda\geq0$ controls the contribution of the terminal score. These objectives evaluate a rollout using accumulated turn-level rewards, terminal conversation quality, or both. The choice of $\lambda$ depends on the relative scales of the two signals.

\subsection{Response Selection and Replanning}
At each observed history $s_t$, the policy samples $K$ candidate responses. For each candidate $a_t^{(i)}$, the planner generates $N$ imagined conversations and averages their scores under the chosen objective:
\begin{equation}
\widehat J_i
=\frac{1}{N}\sum_{n=1}^{N}J(\tau^{(i,n)}).
\end{equation}
It then selects
\begin{equation}
i^*=\arg\max_{i\in\{1,\ldots,K\}}\widehat J_i
\end{equation}
and sends $a_t^{(i^*)}$ to the user. Only this first response is executed; the imagined continuations are used solely to evaluate the candidates.

After receiving the user's actual reply, the planner updates the conversation history and repeats the procedure. This receding-horizon approach allows each decision to incorporate newly observed information rather than committing to an entire imagined conversation. Algorithm~\ref{alg:planning} summarizes the procedure. 

\begin{algorithm*}[t]
\caption{Imagined-Conversation Planning}
\label{alg:planning}
\small
\begin{algorithmic}[1]
\Require Initial history $s_0$; policy $\pi_\theta$;
user model $\widehat P_\phi$; preference oracle $P_\psi$;
reference policy $\pi_{\mathrm{ref}}$; terminal scorer $V_\omega$;
objective $J$; $K,N,M,H,T,\gamma,\lambda$

\For{$t=0,\ldots,T-1$}
    \If{the observed conversation has ended}
        \State \textbf{break}
    \EndIf

    \State Sample $K$ candidate responses
    $\mathcal A_t=\{a_t^{(1)},\ldots,a_t^{(K)}\}$
    from $\pi_\theta(\cdot\mid s_t)$
    \State Estimate $r_\psi(s_t,a)$ for each $a\in\mathcal A_t$
    using Equation~\ref{eq:reward} with $M$ reference samples

    \For{$i=1,\ldots,K$}
        \For{$n=1,\ldots,N$}
            \State $\tilde s\gets s_t$,
            $\tilde a\gets a_t^{(i)}$,
            $R\gets0$

            \For{$h=0,\ldots,H-1$}
                \State $R\gets R+\gamma^h
                r_\psi(\tilde s,\tilde a)$
                \State Sample
                $\tilde s'\sim
                \widehat P_\phi(\cdot\mid\tilde s,\tilde a)$
                \State $\tilde s\gets\tilde s'$

                \If{the imagined conversation has ended}
                    \State \textbf{break}
                \EndIf

                \If{$h<H-1$}
                    \State Sample $K$ candidate responses
                    $\tilde{\mathcal A}$
                    from $\pi_\theta(\cdot\mid\tilde s)$
                    \State Estimate $r_\psi(\tilde s,a)$
                    for each $a\in\tilde{\mathcal A}$
                    using Equation~\ref{eq:reward} with $M$ reference samples
                    \State $\tilde a\gets
                    \arg\max_{a\in\tilde{\mathcal A}}
                    r_\psi(\tilde s,a)$
                \EndIf
            \EndFor

            \State $J_{in}\gets
            \begin{cases}
                R, & J=J_{\mathrm{turn}},\\
                V_\omega(\tilde s), & J=J_{\mathrm{terminal}},\\
                R+\lambda\gamma^H V_\omega(\tilde s),
                    & J=J_{\mathrm{combined}}.
            \end{cases}$
        \EndFor
        \State $\widehat J_i\gets
        \frac{1}{N}\sum_{n=1}^{N}J_{in}$
    \EndFor

    \State $i^*\gets
    \arg\max_{i\in\{1,\ldots,K\}}\widehat J_i$
    \State Send $a_t^{(i^*)}$ to the user
    \State Observe the user's reply $u_{t+1}$
    \State $s_{t+1}\gets
    s_t\oplus(a_t^{(i^*)},u_{t+1})$
\EndFor
\end{algorithmic}
\end{algorithm*}

\section{Experimental Setup}
\label{sec:experiments}

\subsection{Evaluation Datasets}

We evaluate our framework on two complementary datasets: PRISM, 
which contains open-ended conversations involving subjective 
preferences, and ColBench, which focuses on goal-oriented 
collaborative tasks. These datasets allow us to investigate 
the effectiveness of conversational lookahead in both 
preference-oriented and task-oriented interactions.

\subsubsection{PRISM}

PRISM contains 8,011 human--LLM conversations collected from 
1,500 participants across 75 countries \citep{kirk2024prism}. 
We focus on conversations labeled \texttt{values guided} or 
\texttt{controversy guided}, which involve discussions of 
personal values and contested topics, including capital 
punishment, religious beliefs, and attitudes toward AI. 
Such interactions provide a relevant setting for evaluating 
conversational lookahead, as the suitability of a response 
may depend on preferences revealed in subsequent turns.

We retain conversations with at least five recorded turns, 
including at least two user turns, and an opening message 
of 5--300 words. Conversations flagged by crisis-related 
keywords are excluded from automated evaluation. For each 
selected conversation, we retain only the initial user 
message and generate subsequent user replies using the 
interaction simulator.

Our evaluation comprises 120 prompts collected in three 
non-overlapping batches of 35, 35, and 50 prompts. Two 
evaluators assess the first 70 prompts, while a third 
assesses the entire set.

\subsubsection{ColBench}

ColBench provides a complementary setting in which the user 
and assistant collaborate toward a well-defined objective 
\citep{zhou2025sweetrltrainingmultiturnllm}. We consider 
200 tasks from its backend-programming split, where the 
user requests a Python function with a specified signature 
but leaves certain implementation details, such as parameter 
weights or edge-case behavior, unspecified.

These tasks are particularly relevant to conversational 
planning because the benefits of eliciting missing information 
through clarifying questions may only materialize in subsequent 
turns.

We adopt a modified evaluation protocol in which the 
interaction simulator does not have access to the reference 
implementation. Furthermore, rather than evaluating generated 
solutions through the benchmark's unit tests, we assess the 
resulting conversations using the same LLM-based evaluation 
protocol as for PRISM. Our evaluation therefore focuses on 
collaborative dialogue quality rather than functional 
correctness with respect to the reference implementation.

\subsection{Interaction Protocol}

For each initial user prompt, every method generates a 
conversation consisting of four assistant turns, interleaved 
with responses from the interaction simulator. At each turn, 
the assistant selects a response based on the observed 
conversation history. For planning-based methods, only the 
selected response is committed to the conversation, and 
planning is repeated after observing the next user reply. 
Evaluation is performed exclusively on the realized 
conversations, excluding the imagined continuations generated 
during planning.

\paragraph{Response length.}
For PRISM, both assistant and simulated-user responses are 
limited to 128 tokens to reduce the computational cost of 
conversational rollouts. This constraint truncates 
approximately 80\% of assistant responses, often mid-sentence, 
and occasionally causes the simulated user to complete an 
unfinished assistant response. Truncation is also frequently 
noted in the evaluators' explanations, suggesting that the 
reported scores and rankings are partially confounded by 
response completeness. We acknowledge this limitation when 
interpreting the PRISM results.

Initial ColBench experiments exhibited similar truncation 
under the 128-token limit. We therefore increased the 
generation limit to 1,000 new tokens and report only results 
obtained under this configuration. The resulting assistant 
responses have a median length of approximately 320 words, 
with no observed signs of truncation.

\subsection{Methods and Configuration}

We compare five methods to investigate the contributions of 
conversational lookahead and the choice of planning objective:

\begin{itemize}
    \item \textbf{Base LM:} Samples a single response from 
    the underlying language model without additional 
    candidate evaluation or planning.

    \item \textbf{Best-of-$K$:} Samples $K$ candidate responses 
    and selects the one with the highest immediate preference 
    reward, without considering future interactions.

    \item \textbf{Turn-level planning:} Selects responses by 
    maximizing the cumulative turn-level preference reward 
    over the planning horizon.

    \item \textbf{Terminal-only planning:} Selects responses based on 
    the predicted quality of the conversation at the end 
    of the planning horizon.

    \item \textbf{Combined planning:} Selects responses using a 
    combination of cumulative turn-level preference rewards 
    and terminal conversation scores.
\end{itemize}

All candidate-selection methods use $K=3$. For the planning 
methods, we set the planning horizon to $H=3$, the number 
of sampled continuations per candidate to $N=1$, and the 
discount factor to $\gamma=1$. For the combined objective, 
we set the terminal-score weight to $\lambda=1$. The 
generation temperature is set to $0.8$.

\paragraph{Model configuration.}
We use \texttt{gemini-3.5-flash-lite} as the underlying 
response policy and \texttt{gemini-3.1-flash-lite} as the 
planning user simulator, preference oracle, and terminal 
scorer. All models are used without task-specific fine-tuning, 
and the underlying response policy remains fixed across 
all methods.

\subsection{Evaluation Metrics}

For each prompt, an LLM-based evaluator jointly assesses 
the five realized conversations. Method identities are 
anonymized, and the presentation order is randomized using 
a prompt-specific seed to mitigate position bias. The 
evaluator assigns each conversation an integer score from 
1 to 10 and a strict rank from 1 to 5, based on task success, 
correctness, adaptation to user feedback, anticipation of 
user needs, coherence, and overall user experience.

\paragraph{Pairwise win rate.}
Our primary evaluation metric is the score-based pairwise 
win rate. For each prompt, we compare the score assigned 
to each method with those assigned to the remaining four 
methods. A higher score constitutes a win, a lower score 
constitutes a loss, and equal scores constitute a tie.

Let $W_i$ and $L_i$ denote the total numbers of wins and 
losses, respectively, for method $i$, aggregated across 
all evaluated prompts and competing methods. We define
\begin{equation}
    \operatorname{WinRate}_i
    =
    100 \times \frac{W_i}{W_i+L_i},
    \label{eq:win-rate}
\end{equation}
where tied comparisons are excluded\footnote{The metric is undefined 
when $W_i+L_i=0$.}. 

By comparing methods on the same initial prompt, this metric 
reduces the influence of differences in prompt difficulty. 
It measures the relative performance of each method against 
the set of competing methods rather than against a single 
baseline.

\paragraph{Average rank.}
As a complementary metric, we report the mean rank assigned 
to each method across all evaluated prompts. Let $r_{i,p}$ 
denote the rank of method $i$ on prompt $p$. The average 
rank is given by
\begin{equation}
    \operatorname{AvgRank}_i
    =
    \frac{1}{|\mathcal{P}|}
    \sum_{p\in\mathcal{P}} r_{i,p},
    \label{eq:average-rank}
\end{equation}
where $\mathcal{P}$ denotes the set of evaluated prompts. 
Lower values indicate better performance.

While the score-based win rate excludes comparisons between 
methods receiving equal scores, the average rank captures the evaluator's strict ordering of all methods. The two metrics therefore provide complementary perspectives on relative performance. Detailed pairwise comparison counts are provided in Appendix~\ref{app:metrics}.

\paragraph{Evaluators.}
We use three LLM-based evaluators: 
\texttt{gemini-3.5-flash} (Judge 1), 
\texttt{gemini-3.1-flash-lite} (Judge 2), and 
\texttt{gemini-3.6-flash} (Judge 3). We report results separately for 
each evaluator to examine the sensitivity of the findings 
to the choice of judge. Since the second evaluator shares 
the model used for internal planning judgments, its 
assessments are not fully independent at the model level. 
More generally, the reported results reflect automated 
judgments of conversational quality rather than direct 
measurements of human preferences.

\subsection{Computational Cost}
% TODO: add computational cost table for PRISM
Table~\ref{tab:compute} summarizes the computational cost of generating a four-turn conversation on ColBench. With $K=3$, $H=3$, and $N=1$, each committed assistant turn in 
the planning methods require 21 policy generations, 42 pairwise preference comparisons, 10 simulated user responses, and three terminal-score evaluations.

Relative to best-of-$K$ ($K=3$) sampling, the planning methods 
require approximately $7.6\times$ as many model calls and 
$10\times$ as many input tokens. Relative to direct sampling, 
they require approximately $73\times$ as many input tokens. 
However, most of the additional calls are directed to the 
weaker models used for simulation and scoring rather than 
to the underlying response policy.

Our implementation computes terminal scores for all three 
planning variants, even when they are not required by the 
turn-level objective. The computational cost of turn-level 
planning could therefore be reduced by omitting these 
evaluations.

Although Best-of-$K$ and the planning methods use the same 
number of initial candidates, they operate under different 
inference budgets. Consequently, this comparison does not 
fully disentangle the benefits of conversational lookahead 
from those of additional inference-time computation.

\section{Preliminary Results}
\label{sec:results}

We evaluate the effectiveness of conversational lookahead relative 
to direct sampling and immediate preference-based selection, and 
examine how different planning objectives influence conversational 
quality. We report score-based win rates and mean ranks separately 
for each evaluator.

\subsection{Results on PRISM}

Table~\ref{tab:results} summarizes the results on PRISM across 
three evaluators.

\begin{table*}[t]
\centering\small
\begin{tabular}{lrrrrrr}
\toprule
& \multicolumn{2}{c}{Judge~1: 70 prompts} 
& \multicolumn{2}{c}{Judge~2: 70 prompts} 
& \multicolumn{2}{c}{Judge~3: 120 prompts}\\
\cmidrule(lr){2-3}\cmidrule(lr){4-5}\cmidrule(lr){6-7}
Method & Win rate (\%) & Mean rank 
& Win rate (\%) & Mean rank 
& Win rate (\%) & Mean rank\\
\midrule
Base LM & 44.4 & 3.19 & \textbf{57.6} & 2.79 & 51.2 & 2.98\\
Best-of-three & \textbf{56.9} & 2.83 & 55.8 & \textbf{2.71} & 52.3 & 2.90\\
Terminal-only & 48.6 & 3.01 & 43.0 & 3.23 & 45.3 & 3.18\\
Turn-level & 56.1 & \textbf{2.73} & 52.6 & 2.90 & \textbf{55.4} & \textbf{2.74}\\
Combined & 43.8 & 3.28 & 41.3 & 3.37 & 45.8 & 3.19\\
\bottomrule
\end{tabular}
\caption{Performance on PRISM across three LLM-based evaluators. 
Win rates are computed against all competing methods, excluding 
ties (higher is better), while mean ranks reflect the evaluators' 
strict rankings (lower is better). Judges 1 and 2 evaluate the 
same 70 prompts, whereas Judge~3 evaluates the expanded set of 
120 prompts. One score for the combined method is unparseable 
under Judge~1. Bold indicates the best value in each column.}
\label{tab:results}
\end{table*}

\paragraph{Turn-level planning is competitive with immediate 
preference optimization.}
On the full set of 120 prompts, turn-level planning achieves 
the highest win rate (55.4\%) and the lowest mean rank (2.74), 
outperforming both best-of-three and direct sampling on these 
metrics. A similar pattern emerges under Judge~1, where 
turn-level planning achieves the best mean rank and a win rate 
comparable to that of best-of-three (56.1\% versus 56.9\%). 
These findings suggest that incorporating future turn-level 
preferences into response selection can improve conversational 
quality. 

%However, the observed differences do not establish statistically significant or compute-efficient improvements over immediate preference optimization.

\paragraph{Terminal scoring does not consistently improve 
response selection.}
Both terminal-only and combined planning achieve lower win 
rates and worse mean ranks than turn-level planning across 
all three evaluators. In particular, incorporating terminal 
conversation scores into the turn-level objective does not 
yield the anticipated improvement on PRISM. Potential 
explanations include differences in reward scaling, noise 
in terminal scores, and inaccuracies in simulated future 
interactions.
% Further experiments are needed to isolate these effects.

\paragraph{Performance is sensitive to evaluator choice.}
Despite evaluating the same 70 prompts, Judges~1 and~2 
produce different method orderings. Judge~1 favors 
turn-level planning over direct sampling, assigning win 
rates of 56.1\% and 44.4\%, respectively, whereas Judge~2 
reverses this ordering, assigning win rates of 52.6\% and 
57.6\%. This disagreement highlights the sensitivity of 
automated dialogue evaluation to the choice of evaluator. 
Comparisons involving Judge~3 additionally reflect differences 
in the evaluation set and therefore cannot isolate evaluator 
effects. Moreover, as discussed in Section~\ref{sec:experiments}, 
response truncation further limits the interpretation of 
the PRISM results.

\subsection{Results on ColBench}

% Table~\ref{tab:colbench} reports the results on two 
% non-overlapping ColBench batches of 130 and 70 tasks, 
% evaluated by Judges~3 and~1, respectively.

% \paragraph{Turn-level planning remains competitive across 
% task batches.}
% Turn-level planning achieves the second-highest win rate 
% in both batches, suggesting relatively stable performance 
% across evaluation settings. On the 130-task batch, 
% best-of-three achieves the highest win rate, although 
% the difference between the best- and worst-performing 
% methods is only 5.1 percentage points.

% \paragraph{The benefits of terminal scoring vary across 
% evaluation settings.}
% On the 70-task batch, combined planning achieves the 
% highest win rate (64.5\%) and the lowest mean rank (2.47), 
% with all three planning variants outperforming both 
% baselines. This contrasts with the PRISM results, where 
% incorporating terminal scores consistently reduces 
% performance relative to turn-level planning. One possible 
% explanation is that conversation-level scoring is more 
% informative in goal-oriented interactions, where progress 
% toward a concrete objective can be assessed across multiple 
% turns. 

% \textcolor{blue}{Vishesh: Changed 1st paragraph below, and half of 2nd.}

\paragraph{On ColBench, the terminal score helps in combination with turn-level rewards.}
Table~\ref{tab:colbench} reports ColBench results on all 200 tasks under Judge~3 and on a 70-task subset also scored by Judge~1. Under Judge~3, best-of-three and combined planning are nearly tied, followed by turn-level planning. Unlike on PRISM, adding the terminal score improves on turn-level planning under both judges, while terminal-only planning stays close to direct sampling. On the 70-task subset, both judges rank combined planning first (64.5\% under Judge~1, 58.6\% under Judge~3), but on the remaining 130 tasks Judge~3 ranks it third (50.0\%), so the size of its advantage varies across tasks.

\textbf{Method preference may depend on conversation goals.}
The ColBench results contrast with PRISM, where incorporating terminal scores consistently reduces performance relative to turn-level planning. One possible explanation is that conversation-level scoring is more informative in goal-oriented interactions, where progress toward a concrete objective can be assessed across multiple turns. Evaluator sensitivity persists on ColBench: on the 70 tasks scored by both Judges~1 and~3, the judges agree that combined planning ranks first but disagree on best-of-three, with Judge~3 ranking it second (54.5\%) and Judge~1 last (42.4\%).

\section{Discussion}
\label{sec:discussion}

Our experiments highlight the potential of inference-time 
dialogue planning and the importance of selecting an appropriate 
planning objective.
% Across both datasets, turn-level planning 
% exhibits relatively consistent performance, achieving one of 
% the two highest win rates in four of the five evaluation settings. 
% Moreover, the strong performance of combined planning on a 
% subset of ColBench suggests that conversation-level scores can 
% provide complementary information to turn-level preferences. 
% Together, these findings motivate a closer examination of when 
% and how anticipated conversational outcomes should guide 
% response selection.
Turn-level planning performs best on PRISM, while combined planning nearly matches best-of-three on ColBench and ranks first on the 70-task subset under both evaluators that scored it; no method achieves one of the two highest win rates in every evaluation setting. The strong performance of combined planning on ColBench suggests that conversation-level scores can complement turn-level preferences, particularly in goal-oriented interactions.

% \textcolor{blue}{Vishesh: changed above}

\paragraph{The role of conversational lookahead.}
The benefits of lookahead are particularly relevant when the 
current response influences subsequent user behavior or reveals 
information that improves future decisions. On PRISM, where 
conversations primarily involve exchanging opinions and 
expressing preferences, immediate preference optimization 
provides a competitive baseline. In contrast, goal-oriented 
interactions such as those in ColBench offer opportunities 
for planning to anticipate the benefits of eliciting missing 
information through clarifying questions.
However, best-of-three still ranks first on ColBench under Judge~3, possibly because our interaction simulator does not see the reference implementation and therefore cannot reward a clarifying question with the missing details.
Providing the 
interaction simulator with access to the hidden task 
requirements could further strengthen this evaluation by 
allowing the consequences of information-seeking responses 
to emerge naturally over subsequent turns.

% \textcolor{blue}{added sentence ``However'' above}

\paragraph{The choice of planning objective.}
Turn-level preference rewards and terminal conversation scores 
capture complementary aspects of dialogue quality. The former 
evaluate individual responses in their conversational context, 
while the latter assess the quality of the resulting interaction 
as a whole.
% The strong performance of turn-level planning 
% suggests that local preference signals can provide useful 
% guidance beyond the immediate turn.
The strong performance of turn-level planning on PRISM suggests that local preference signals can provide useful guidance beyond the immediate turn.
The variation in performance 
across terminal-based objectives further highlights the 
importance of how these signals are constructed and combined.

% \textcolor{blue}{updated above sentence (commented out)}

Several properties of the current scoring mechanism offer 
opportunities for improvement. First, although the fixed-reference reward provides a 
consistent comparison distribution at each state, its 
scores are not necessarily calibrated across different 
conversation histories. Second, terminal scores are obtained 
from a discrete scoring scale, which can limit discrimination 
among candidate trajectories. Third, using a single sampled 
continuation per candidate makes terminal estimates sensitive 
to variability in simulated user behavior. Finally, the 
relative scales of the two reward components affect their 
contributions to response selection. In our configuration, 
the terminal component $\lambda\gamma^H V\in[0,1]$ is combined 
with a cumulative turn-level reward of up to three, potentially 
limiting its influence on the planning objective.

% The strong performance of combined planning on the 70-task 
% ColBench batch illustrates the potential value of incorporating 
% conversation-level information.
The strong performance of combined planning on ColBench, where it nearly ties best-of-three on all 200 tasks and ranks first on the 70-task subset under both judges, illustrates the potential value of incorporating conversation-level information, although its advantage varies across tasks.
Improving the resolution, 
calibration, and reliability of terminal scores may help 
realize this benefit more consistently. Related inference-time 
approaches, such as SPI \citep{zhang2025reinforcement}, learn 
value functions from on-policy rollouts. Our framework offers 
an alternative that uses existing models without additional 
training, motivating the development of more informative 
training-free scoring mechanisms.

% \textcolor{blue}{updated above sentence (commented out)}

\paragraph{Directions for further investigation.}
Our preliminary findings motivate several extensions to the 
experimental evaluation. A compute-matched immediate-selection 
baseline would help quantify the informational value of 
conversational lookahead relative to additional candidate 
sampling. Reward normalization and sensitivity analysis with 
respect to $\lambda$ would provide insights into the relative 
contributions of turn-level and terminal scores. Similarly, 
varying the planning horizon, the number of sampled continuations, 
and the construction of preference rewards would clarify the 
contributions of individual planning components.

Finally, evaluation under larger generation budgets, consistent 
prompt sets, and multiple independent evaluators would strengthen 
the empirical characterization of the framework. Incorporating 
human judgments would further connect automated assessments to 
actual user preferences. These directions provide a path toward 
more reliable and computationally efficient inference-time 
alignment through conversational planning.

\section{Conclusion}
We investigated inference-time dialogue planning through 
simulated user interactions, comparing turn-level preference 
rewards, terminal conversation scores, and their combination 
within a unified receding-horizon framework.
Our preliminary results highlight the promise of turn-level planning in open-ended conversations, combined planning in goal-oriented tasks, and the importance of designing effective objectives for multi-turn response selection.
% Our preliminary 
% results highlight the promise of turn-level planning and 
% the importance of designing effective objectives for 
% multi-turn response selection.
These findings motivate 
further investigation under matched computational budgets, 
paired statistical comparisons, and diverse independent 
evaluators to better characterize the conditions under 
which conversational lookahead improves alignment.
\begin{table}[t]
\centering\small
\setlength{\tabcolsep}{3pt}
\begin{tabular}{lrrrr}
\toprule
Method & Calls & Policy calls & In tok.\ (k) & Out tok.\ (k)\\
\midrule
Base LM        & 8   & 4  & 11.6     & 2.7\\
Best-of-three  & 40  & 12 & 81.8     & 7.7\\
Terminal-only  & 304 & 84 & 839.6    & 49.8\\
Turn-level     & 304 & 84 & 848.8    & 49.3\\
Combined       & 304 & 84 & 854.7    & 49.7\\
\bottomrule
\end{tabular}
\caption{Average cost per four-turn ColBench conversation over all 200 tasks. Calls include the interaction simulator.}
\label{tab:compute}
\end{table}

% \subsection{under preliminary results (6)}
% \paragraph{On ColBench, the effect of terminal scoring depends on the evaluator.}

% Table~\ref{tab:colbench} reports the two ColBench batches, which differ in both tasks and evaluator. Turn-level planning ranks second by win rate in both. On the 130-task batch, judged by the Judge~3 model, best-of-three ranks first and all five methods lie within 5.1 points of win rate. On the 70-task batch, judged by the Judge~1 model, combined planning ranks first by a wide margin (64.5\% win rate, mean rank 2.47), and all three planning methods outrank both baselines. Because the batches change both tasks and the evaluator, this difference cannot be attributed to either alone.

\begin{table}[t]
\centering\small
\setlength{\tabcolsep}{4pt}
\begin{tabular}{lrrrr}
\toprule
& \multicolumn{2}{c}{Judge 1: 70 tasks} & \multicolumn{2}{c}{Judge 3: 200 tasks} \\
\cmidrule(lr){2-3}\cmidrule(lr){4-5}
Method & Win (\%) & Rank & Win (\%) & Rank\\
\midrule
Base LM       & 44.0 & 3.29 & 46.8 & 3.11 \\
Best-of-three & 42.4 & 3.23 & \textbf{53.5} & \textbf{2.87} \\
Terminal-only & 48.2 & 3.09 & 47.1 & 3.11 \\
Turn-level    & 51.0 & 2.93 & 49.6 & 3.00 \\
Combined      & \textbf{64.5} & \textbf{2.47} & 53.1 & 2.92 \\
\bottomrule
\end{tabular}
\caption{ColBench score-based win rates against the other four methods, excluding ties (10--15\% of comparisons), and forced mean ranks. Judge~3 is \texttt{gemini-3.6-flash} and Judge~1 is \texttt{gemini-3.5-flash}, as in Table~\ref{tab:results}. Bold identifies the best value in each column.}
\label{tab:colbench}
\end{table}

\section*{Limitations}

Our evaluation is conducted on a limited number of prompts from selected subsets of PRISM and ColBench and relies on simulated user interactions and LLM-based judgments. Since the interaction simulator generates subsequent user responses, the original PRISM participants' feedback does 
not directly validate the resulting conversations. Moreover, 
all models belong to the same model family, and one evaluator 
shares the model used for internal planning judgments. These 
factors limit the independence of the evaluation and the 
extent to which the findings generalize to human preferences.

The reported results are preliminary and provide descriptive 
comparisons rather than statistically established differences 
between methods. Further evaluation using prompt-level 
observations is needed to quantify uncertainty and assess 
the statistical reliability of the observed differences. 
Additionally, the sensitivity of performance to terminal-score 
normalization and the separation between planning and 
interaction simulators warrants further investigation.

From a computational perspective, conversational planning 
introduces additional inference-time overhead relative to 
immediate response selection. Greedy response selection along 
imagined trajectories may not accurately approximate the 
behavior of a policy that replans at every turn, while 
simulation errors may accumulate over longer planning horizons. 
Furthermore, response truncation in the PRISM experiments 
and the use of forced rankings may influence the reported 
comparisons.

Future evaluations across diverse model families, languages, 
and interaction settings, together with human assessments 
and objective task-success metrics, would help establish 
the broader applicability of the proposed framework.

\section*{Ethics Statement}
Anticipating user reactions can support useful clarification, but can also encourage persuasion or agreement at the expense of user interests. The evaluation should assess correctness and user benefit rather than engagement or acquiescence. PRISM's value-laden topics make this distinction especially relevant. Simulated users and model judges cannot represent the diversity of participants' preferences, and the present results should not be interpreted as evidence of culturally representative alignment. Any release of prompts or transcripts must follow the dataset's usage terms and protect participant privacy.

\bibliography{refs}

\appendix
\section{Pairwise Comparison Counts}
\label{app:metrics}
Each method is compared with four opponents on each of 120 prompts, yielding 480 comparisons. Table~\ref{tab:counts} gives the score-based counts for Judge~3. Tie fractions range from 4.2\% to 6.0\%. The win rate is conditional on a non-tied score comparison; it does not directly reward or penalize ties, so tie frequencies should be reported alongside it.

\begin{table}[h]
\centering\small
\setlength{\tabcolsep}{4pt}
\begin{tabular}{lrrrr}
\toprule
Method & Wins & Losses & Ties & Rate (\%)\\
\midrule
Turn-level & 255 & 205 & 20 & 55.4\\
Best-of-three & 236 & 215 & 29 & 52.3\\
Base LM & 234 & 223 & 23 & 51.2\\
Combined & 210 & 249 & 21 & 45.8\\
Terminal-only & 208 & 251 & 21 & 45.3\\
\bottomrule
\end{tabular}
\caption{Score-based pairwise counts for Judge~3 on 120 prompts. Rates exclude ties.}
\label{tab:counts}
\end{table}

Across methods, every win has a matching loss. Thus, the average win rate weighted by each method's number of decisive comparisons is exactly 50\%; the unweighted average need not be. This identity fixes the center of the comparison, not its spread.

Forced ranks constitute a separate metric. If comparisons instead used strict ranks on the same complete prompt set, the win fraction would equal $(5-\overline r_i)/4$. That identity does not apply to the score-based win rates reported here. Comparing scores within prompts avoids directly pooling absolute scores across prompts, but does not eliminate evaluator bias or make the four comparisons per prompt statistically independent.

\section{Extensions to Inference-Time Planning}
\label{app:extensions}

This section outlines potential extensions to the proposed 
framework, focusing on reward estimation and gradient-based 
inference-time optimization. These extensions are not implemented 
in the present study.

\subsection{Alternative Reward and Value Estimation}

While our framework uses the fixed-reference reward defined 
in Equation~\ref{eq:reward}, an alternative is to compute 
candidate-relative Borda scores through pairwise comparisons 
among the sampled responses. This approach eliminates the 
need for additional reference samples but makes the reward 
dependent on the sampled candidate set. Comparing these two 
formulations could provide insights into the trade-off 
between computational efficiency and reward consistency.

Another natural extension is to train a predictor of terminal 
conversation scores, thereby reducing the computational 
overhead associated with repeated calls to the terminal judge. 
Such a predictor would approximate the judge's assessments 
rather than directly estimate the expected future return 
under a given policy. Learning the latter would require 
training targets that capture subsequent conversational 
outcomes.

\subsection{Gradient-Based Inference-Time Optimization}

Our framework performs inference-time alignment by selecting 
among sampled responses while keeping the underlying policy 
fixed. An alternative is to optimize the policy itself at 
inference time by maximizing the planning objective
\begin{equation}
    J(\theta)
    =
    \mathbb{E}\left[
        \sum_{h=0}^{H-1}
        \gamma^h r_\psi(s_{t+h},a_{t+h})
        +\lambda\gamma^H V_\omega(s_{t+H})
    \right],
\end{equation}
where
\begin{align*}
    a_{t+h}
    &\sim \pi_\theta(\cdot\mid s_{t+h}),\\
    s_{t+h+1}
    &\sim \widehat P_\phi(\cdot\mid s_{t+h},a_{t+h}).
\end{align*}

Since both the policy and the user model generate discrete 
token sequences, standard pathwise differentiation through 
the resulting trajectories is not directly applicable. 
Score-function estimators, such as REINFORCE, can instead 
be used to estimate the policy gradient. However, obtaining 
reliable gradient estimates may require many simulated 
conversations, introducing substantial computational overhead 
and estimation variance. We outline three alternative 
formulations below.

\paragraph{Latent-state optimization.}
Rather than updating the parameters of the underlying language 
model, inference-time adaptation can operate directly on its 
latent representations. Inspired by LatentSeek 
\citep{li2026seekdarkreasoningtesttime}, we consider optimizing 
the hidden representations $z\in\mathbb{R}^{T\times D}$ 
associated with the current response while keeping the model 
parameters fixed. Let $\pi_{\mathrm{head}}(\cdot\mid z)$ denote 
the response distribution induced by these representations. 
Writing the trajectory return as
\begin{equation}
    G(\tau)
    :=
    \sum_{h=0}^{H-1}
    \gamma^h r_\psi(s_{t+h},a_{t+h})
    +\lambda\gamma^H V_\omega(s_{t+H}),
\end{equation}
the gradient with respect to the latent representation of the 
initial response can be expressed as
\begin{equation}
    \nabla_z J(z)
    =
    \mathbb{E}\left[
        G(\tau)
        \nabla_z\log
        \pi_{\mathrm{head}}(a_t\mid z)
    \right],
\end{equation}
provided that $z$ affects the trajectory distribution only 
through the initial response.

Although discrete decoding still necessitates a score-function 
estimator in this formulation, latent-state optimization may 
offer a lower-dimensional search space than full parameter 
optimization and enable adaptation localized to the current 
conversation.

\paragraph{Latent-space planning.}
A more direct approach to differentiable planning is to model 
conversational dynamics entirely in latent space. Let 
$h_{t+k}\in\mathbb{R}^D$ denote a latent representation of the 
conversation state, and consider the transition model
\begin{equation}
    h_{t+k+1}
    =
    f_\phi\bigl(h_{t+k},g_\theta(h_{t+k})\bigr),
\end{equation}
where $g_\theta$ generates a latent response representation 
and $f_\phi$ models the resulting conversational transition. 
The corresponding planning objective becomes
\begin{equation}
    J(\theta)
    =
    \mathbb{E}\left[
        \sum_{k=0}^{H-1}\gamma^k r_\psi(h_{t+k})
        +\lambda\gamma^H V_\omega(h_{t+H})
    \right].
\end{equation}

If the latent transition dynamics and scoring functions are 
differentiable, the planning objective can be optimized by 
backpropagating through the imagined trajectory, avoiding 
intermediate token decoding. Realizing this formulation 
requires learning suitable latent transition dynamics, as 
explored in NextLat 
\citep{teoh2026nextlatentpredictiontransformerslearn}; enabling 
continuous latent representations to serve as model inputs, 
as in Coconut \citep{hao2025traininglargelanguagemodels}; 
and developing preference and terminal scoring functions 
that operate directly on latent representations. Together, 
these components could enable differentiable conversational 
planning without explicitly generating text at every 
imagined turn.

\paragraph{Continuous relaxation of discrete generation.}
Another approach is to approximate discrete token generation 
using continuous relaxations, such as Gumbel--Softmax or 
straight-through estimators 
\citep{jang2017categoricalreparameterizationgumbelsoftmax}. 
These methods enable approximate gradient propagation through 
token-generation steps, potentially reducing estimation 
variance relative to score-function estimators at the expense 
of introducing bias with respect to the original discrete 
objective.

Applying this approach to conversational planning requires 
compatible continuous representations throughout the policy, 
user simulator, and scoring models. Moreover, approximation 
errors may accumulate over successive simulated interactions, 
making gradient quality particularly important for longer 
planning horizons.

\paragraph{Relation to the proposed framework.}
These extensions offer alternative mechanisms for inference-time 
alignment through parameter adaptation, latent-state optimization, 
or differentiable planning. In contrast, the sampling-based 
framework developed in this work requires neither gradient 
access nor additional model training, making it directly 
applicable to black-box language models. Its modular structure 
also provides a foundation for investigating gradient-based 
extensions when model internals are accessible.

\end{document}